\documentclass[10pt,conference, final]{IEEEtran}
\IEEEoverridecommandlockouts
\usepackage{amsmath,amssymb,amsfonts}
\usepackage{algorithmic}
\usepackage{graphicx}
\usepackage{textcomp}
\usepackage{xcolor}
\def\BibTeX{{\rm B\kern-.05em{\sc i\kern-.025em b}\kern-.08em
    T\kern-.1667em\lower.7ex\hbox{E}\kern-.125emX}}

\usepackage[utf8]{inputenc}
\usepackage[T1]{fontenc}
\usepackage{microtype}
\usepackage[ngerman,english]{babel}
\usepackage{listings} %
\usepackage{amsmath}
\usepackage[hidelinks]{hyperref}
\usepackage{cleveref}
\usepackage{multicol}
\usepackage[acronym]{glossaries}
\usepackage[commandnameprefix=always,todonotes={textsize=small,obeyFinal}]{changes}
\usepackage{tikz}
\usetikzlibrary{arrows.meta,calc,fadings}
\usepackage[binary-units=true,per-mode=repeated-symbol]{siunitx}
\usepackage{dblfloatfix}
\usepackage{booktabs}
\usepackage{minted}
\usepackage{subcaption}
\usepackage{caption}
\usepackage{transparent}
\usepackage{rotating}
\usepackage{csquotes}

\definecolor{color0}{HTML}{1f77b4}  %
\definecolor{color1}{HTML}{ff7f0e}  %
\definecolor{color2}{HTML}{2ca02c}  %
\definecolor{color3}{HTML}{d62728}  %
\definecolor{color4}{HTML}{9467bd}  %
\definecolor{color5}{HTML}{8c564b}  %
\definecolor{color6}{HTML}{e377c2}  %
\definecolor{color7}{HTML}{7f7f7f}  %
\definecolor{color8}{HTML}{bcbd22}  %
\definecolor{color9}{HTML}{17becf}  %

\usetikzlibrary{calc,backgrounds,fit}
\usetikzlibrary{arrows,arrows.meta,bending,positioning,calc,patterns,backgrounds,fit,decorations.pathreplacing,shapes.geometric}
\setminted{tabsize=4,fontsize=\footnotesize,frame=single,rulecolor=\color{black}}
\setmintedinline{bgcolor=white!0}

\newcommand{\mycitestyle}{ieee}
\IfFileExists{ieee-comp.cbx}{
	\renewcommand{\mycitestyle}{ieee-comp}
}{}
\usepackage[backend=biber,maxbibnames=1,minbibnames=1,mincitenames=1,giveninits=true,sorting=none,style=ieee,citestyle=\mycitestyle,doi=true,eprint=false,isbn=false,url=false]{biblatex}
\newacronym{BSS2}{BSS\protect\nobreakdash-2}{BrainScaleS\protect\nobreakdash-2}
\newacronym{BSS1}{BSS}{BrainScaleS}
\newacronym{HICANN}{HICANN\protect\nobreakdash-X}{High Input Count Analog Neural Network}
\newacronym{FPGA}{FPGA}{field-programmable gate array}
\newacronym{ASIC}{ASIC}{application-specific integrated circuit}
\newacronym{DAC}{DAC}{digital-to-analog converter}
\newacronym{ADC}{ADC}{analog-to-digital converter}
\newacronym{API}{API}{application programming interface}
\newacronym{UI}{UI}{user interface}
\newacronym{AI}{AI}{artificial intelligence}
\newacronym{SNN}{SNN}{spiking neural network}
\newacronym{BPTT}{BPTT}{backpropagation through time}
\newacronym{AdEx}{AdEx}{adaptive exponential integrate-and-fire}
\newacronym{OU}{OU}{Ornstein-Uhlenbeck}
\newacronym{LLM}{LLM}{large language model}
\newacronym{ESS}{ESS}{Executable System Specification}
\newacronym{HWITL}{HW-ITL}{hardware-in-the-loop}

\begin{document}

\title{A Composable Framework Enabling Substrate-Aware Training for Mixed-Signal Neuromorphic Hardware}%

\author{%
Tim~Auberer,
Elias~Arnold,
Eric~Müller,
and~Johannes~Schemmel%
\thanks{Corresponding author: Tim Auberer.
TA (e-mail: tauberer@kip.uni-heidelberg.de), EA and JS are with the Institute of Computer Engineering, Heidelberg University, Heidelberg, Germany.
EM is with the Kirchhoff-Institute of Physics, Heidelberg University, Heidelberg, Germany (e-mail: mueller@kip.uni-heidelberg.de).}%
}

\maketitle

\glsunset{ASIC}
\glsunset{HICANN}

\begin{abstract}
Training \glsentrylongpl{SNN} with machine-learning-inspired gradient methods on mixed-signal neuromorphic hardware is challenging:
physical substrates are `non-differentiable', only partially observable, and exhibit stochasticity, finite dynamic ranges, and deviations from idealized mathematical models.
Systems such as \gls{BSS2} emulate time-continuous \acrlong{AdEx} neuron dynamics in analog circuits, typically accelerated by \num{1000}-fold compared to biological real time, combined with digital spike routing.
Although \acrlong{HWITL} training has been used over the past decade on \acrlong{BSS1} architectures to compensate for substrate imperfections by injecting hardware measurements into the forward pass, parameter updates still commonly rely on gradients derived from idealized dynamics, causing gradient misalignment when hardware non-idealities substantially distort circuit behavior.
In this work, we extend our PyTorch-based \texttt{hxtorch} framework with modular behavioral models of non-ideal behavior, using \gls{BSS2} as an example.
Using just-in-time code generation, the simulation algorithm is dynamically assembled at runtime to include only user-selected effects.
We provide both a hardware-aware mode --- which incorporates effects such as range saturation into the backward pass --- for substrate-aware training, and a hardware-unaware mode for software-hardware co-design.
Additionally, we introduce automated routines to characterize and extract noise and range-bound parameters directly from \gls{BSS2} hardware, demonstrating a faithful reproduction of circuit-level temporal noise and saturation limits in simulation.

\end{abstract}


\section{Introduction}
In recent years, \gls{AI} has experienced rapid growth, with \glspl{LLM} and increasingly autonomous \gls{AI} agents becoming widely adopted.
Their growing computational demands, particularly due to complex reasoning and multi-step inference, raise concerns about the energy consumption and sustainability of modern \gls{AI} systems~\cite{iea2026questions, oviedo2026energy}.
In contrast, the human brain achieves remarkable computational capabilities within a tight energy budget~\cite{balasumbramanian2021brain}.
Inspired by this efficiency, \glspl{SNN} have emerged as a promising approach to energy-efficient computing by exploiting sparse, event-driven information processing~\cite{yamazaki2022spiking}.
However, fully leveraging their potential requires hardware architectures capable of efficiently emulating neuronal dynamics and processing sparse event-based communication.
While digital neuromorphic architectures already offer substantial efficiency gains through optimized event-based routing and localized memory, physical computing with analog circuits provides additional advantages in both energy efficiency and emulation speed by directly exploiting device physics to emulate continuous-time neuronal dynamics in parallel \cite{moitra2024inmemory,pehle2022brainscales2}.

However, such analog compute platforms are susceptible to hardware-specific non-idealities, like temporal and fixed-pattern noise or a finite analog value range limited by the supply voltage, which may distort the intended behavior.
Gradient-based learning on such systems is often implemented via \gls{HWITL} training~\cite{schmitt2017neuromorphic,yao2020fully}, where the parameter updates are calculated on conventional hardware such as GPUs or CPUs, based on the forward pass results from the corresponding neuromorphic hardware.
Alternatively, \gls{SNN} models can be trained off-chip in a neuromorphic simulation framework, before deploying them onto a specialized compute substrate \cite{quintana2025realistic,cakal2024gradient}.
In both cases, if the gradient calculations are based on idealized mathematical models that do not take the hardware-specific effects of the neuromorphic substrate into account, this leads to imprecisions in the parameter updates.
This misalignment %
can be mitigated by more hardware-accurate simulation models.
Apart from making training more effective, such hardware-adapted simulations can also facilitate the investigation of how individual hardware-specific effects influence the training dynamics of a model, as they provide a controlled and freely configurable environment without the limitations imposed by hardware-specific data readout capabilities.
This can be useful for evaluating the resilience of existing model architectures to specific non-idealities, as well as for developing methods to improve their robustness against such effects.
Conversely, these simulations also allow for investigating how modifications to the hardware itself could affect training performance and are thus crucial for software-hardware co-development.

We have developed behavioral models to mimic several different hardware-specific effects, which analog/digital mixed-signal hardware substrates are typically susceptible to, and implemented them in a modular fashion into the time-discrete simulation and training framework hxtorch (\href{github.com/electronicvisions/hxtorch}{https://github.com/electronicvisions/hxtorch})~\cite{spilger2023hxtorchsnn,arnold2025scalable}.
We used the \acrfull{BSS2} neuromorphic system~\cite{pehle2022brainscales2} to verify our models, partly by faithfully recreating the effects in hxtorch using automated routines that we developed for the quantitative characterization of hardware-specific effects on \gls{BSS2}.
Specifically, we extended hxtorch with support for modeling circuit-to-circuit parameter mismatch, circuit-intrinsic noise and dynamic range limits, \gls{ADC}-induced measurement noise and readout range bounds, as well as weight discretization, weight saturation, and the loss of spike events during digital routing.

A key feature of our implementation is the flexibility to independently select which individual hardware-specific effects should be modeled for each simulation module (e.g., synapse projections or neuron populations).
Based on this selection, the corresponding simulation code is constructed at runtime, ensuring that only the required algorithmic components are included.

Furthermore, where applicable, we provide the option to choose between two different backpropagation modes, each serving a distinct purpose.
In hardware-aware backpropagation, the backward pass accounts for the modeled hardware-specific effects, useful for hardware-aware training.
In contrast, using the hardware-unaware mode does not adjust the backward pass for hardware-specific non-idealities, but only the forward pass.
Consequently, parameter updates in this mode are computed according to the idealized dynamics, unaware of the hardware-specific effects.
This is useful for software-hardware co-design, searching for resilient network architectures or investigating the influence of changing hardware attributes.

\subsection{Related Work}

For the mixed-signal neuromorphic computing substrates DYNAP-SE~\cite{moradi2018dynaps} and DYNAP-SE2~\cite{richter2024dynapse2}, the simulation frameworks ARCANA~\cite{quintana2025realistic} and DynapSim~\cite{cakal2024gradient} 
account for synaptic weight discretization and circuit-to-circuit mismatch in the tunable parameters of synapses and neurons during simulation.
The simulators have been employed for off-chip training, where accounting for these substrate-specific non-idealities during training enabled the successful deployment of several network architectures on both hardware substrates for inference.

For the \acrlong{BSS1} wafer-scale system~\cite{schmidt2023commissioning,schemmel2010iscas}, a simulator called \gls{ESS}~\cite{petrovici2014characterization} was developed to reproduce the behavior of the hardware substrate.
Similar to this work and the aforementioned frameworks for the DYNAP family, the \gls{ESS} does not perform a transistor-level hardware simulation.
Instead, it extends the simulation algorithm of the idealized model dynamics with hardware-specific effects:
the \gls{ESS} reproduces the digital communication infrastructure of \acrlong{BSS1} at spike-event level, thereby accounting for event jitter and loss.
Furthermore, it models circuit-to-circuit mismatch of the synaptic weights and neuron parameters.

Similarly, memristor-based mixed-signal hardware designed specifically for neural network training is also susceptible to unintended behavior.
SIMBRAIN~\cite{xu2026simbrain} has been developed for the co-design and evaluation of memristor-based synaptic arrays.
Its focus lies on memristor-specific non-idealities, such as asymmetric responses of memristors to opposing control signals, temporal variations in memristor characteristics, and wear- or fabrication-induced state pinning.
It also accounts for effects that are commonly encountered in analog hardware, such as limited memristor conductance resolution due to constraints in system control, as well as circuit-to-circuit and device-to-device variations.

Digital neuromorphic substrates offer validation frameworks, such as Compass~\cite{preissl2012compass} and the NorthPole Validator~\cite{andreopoulos2025northpole} for IBM's TrueNorth~\cite{merolla2014million} and NorthPole~\cite{dharmendra2023neural} systems, respectively.
Unlike mixed-signal substrates, purely digital hardware does not exhibit trial-to-trial, circuit-to-circuit, or device-to-device variability that affects the emulation results.
Consequently, these validators focus on modeling hardware-specific effects regarding numerical properties, like low-precision arithmetics, and the interconnection between different system components via detailed models on an architectural level, including latency, bandwidth and buffer limitations, as well as routing and scheduling constraints.
They are primarily used for software-hardware co-design purposes.%

\section{Background}

\subsection{The \glsentrylong{BSS2} system}
The \gls{BSS2}~\cite{pehle2022brainscales2} system consists of the mixed-signal \gls{ASIC} \gls{HICANN} \cite{pehle2022brainscales2}, which emulates neuronal dynamics, and an \gls{FPGA}, which serves as an interface for system control and data transfer.
The \gls{HICANN} \gls{ASIC} combines digital circuits for routing spike events and retrieving recorded data with analog neuron circuits capable of emulating the time-continuous dynamics of the \gls{AdEx} model.
Incoming spike events are routed into the synapse arrays, where they trigger analog current pulses in the corresponding synaptic columns.
The pulse amplitudes are determined by synaptic weights configurable via 6-bit digital values, with excitatory and inhibitory synapses implemented separately.
The resulting synaptic currents are integrated and serve as input for the neuron circuits.
Each of the observable quantities, namely excitatory and inhibitory input currents, membrane voltage and adaptation current, is represented by a corresponding voltage in the respective circuits and can be recorded using the on-chip parallel \glspl{ADC}.
The spike events generated by the neurons are recorded as well, and complex topologies can be realized via routing of these on-chip events.

\subsection{Training \glspl{SNN} on \glsentrylong{BSS2} using hxtorch}
\begin{figure}[tb]
    \centering
    \def\HNchipImage{\includegraphics[height=12mm]{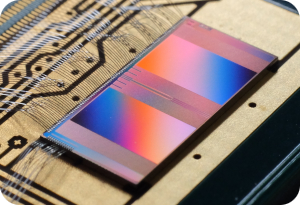}}
    \definecolor{HNideal}{HTML}{E69F00}%
\definecolor{HNhw}{HTML}{3E9B5F}%
\definecolor{HNneutral}{HTML}{2C7FB8}%
\definecolor{HNnodeFill}{HTML}{FFFFFF}%
\definecolor{HNinputBg}{HTML}{EEF4FA}%
\definecolor{HNin}{HTML}{2C7FB8}%
\definecolor{HNhiddenBg}{HTML}{FBF3E4}%
\definecolor{HNhwBg}{HTML}{EDF5EE}%
\def\HNtint{22}%
\definecolor{HNchip}{HTML}{D9D9D9}%
\definecolor{HNsep}{HTML}{A6A6A6}%
\definecolor{HNlabel}{HTML}{555555}%
\def\HNfontMain{\fontsize{8}{9.6}\selectfont}%
\def\HNfontSmall{\fontsize{6}{7}\selectfont}%
\ifdefined\HNchipImage\else\def\HNchipImage{}\fi%
\begin{tikzpicture}[x=1mm, y=1mm, font=\HNfontMain, line cap=round, line join=round]
\pgfdeclarelayer{HNbg}\pgfdeclarelayer{HNedges}
\pgfsetlayers{HNbg,HNedges,main}
\tikzset{
  HNlw/.style={line width=0.6pt},
  HNtip/.style={-{Stealth[length=1.7mm,width=1.35mm]}},
  ideal/.style={HNlw, HNtip, draw=HNideal},
  hw/.style={HNlw, HNtip, draw=HNhw, rounded corners=2mm},
  plain/.style={HNlw, HNtip, draw=HNneutral, rounded corners=2mm},
  st/.style={fill=HNnodeFill, rounded corners=1.3mm,
             minimum width=9mm, minimum height=5.5mm, inner sep=0.6mm},
  group/.style={rounded corners=2.5mm, fill=#1},
  hwnode/.style={st, draw=none, fill=HNhw!\HNtint},   %
  innode/.style={st, draw=none, fill=HNin!\HNtint},   %
  idealnode/.style={st, fill=HNideal!\HNtint},       %
  both/.style={st, path picture={
      \fill[HNideal!\HNtint, sharp corners] (path picture bounding box.north west) rectangle (path picture bounding box.south);
      \fill[HNhw!\HNtint, sharp corners] (path picture bounding box.north) rectangle (path picture bounding box.south east);}},
  title/.style={anchor=south west, inner sep=0, font=\HNfontMain\bfseries},
}
\def\W{86.46}                                             %
\def\cA{17.5} \def\cB{37} \def\cC{56.5} \def\cDots{71.5}  %
\def\bxL{9} \def\bxR{79.5}                                %
\def\yIn{-11.5}                                            %
\def\yI{-25} \def\yV{-34.5} \def\yZ{-44}                  %
\def\ySep{-52}                                            %
\def\yZhw{-60} \def\yVhw{-69}                             %
\def\yChip{-84.5}                                         %
\def\yBot{-92.5}
\def\hwZ{1.1} \def\hwV{3.3}                               %
\def\xInL{6.2}                                            %
\def\tipD{1.6}                                            %
\def\yTop{-7}%
\pgfmathsetmacro\HNbbL{(0.5+\bxR)/2-\W/2}%
\path[use as bounding box] (\HNbbL,\yTop) rectangle (\HNbbL+\W,\yBot);

\draw[HNsep, line width=0.6pt, dash pattern=on 3pt off 2pt] (0.5,\ySep) -- (\bxR,\ySep);
\node[rotate=90, font=\HNfontMain\bfseries] at (2.4,{(\yTop+\ySep)/2}) {Simulation};
\node[rotate=90, font=\HNfontMain\bfseries] at (2.4,{(\ySep+\yBot)/2}) {Emulation};

\begin{pgfonlayer}{HNbg}
\fill[group=HNinputBg]  (\bxL,\yIn+4) rectangle (\bxR,\yIn-4);
\fill[group=HNhiddenBg] (\bxL,\yI+4.8) rectangle (\bxR,\yZ-4.8);
\fill[group=HNhwBg]     (\bxL,\yZhw+4.8) rectangle (\bxR,\yVhw-4.8);
\end{pgfonlayer}

\foreach \c/\n/\s in {\cA/0/t-1, \cB/1/t, \cC/2/t+1}{
  \node[innode] (in\n) at (\c,\yIn) {$z^{\mathrm{in}}_{\s}$};
  \node[idealnode] (I\n) at (\c,\yI) {$I_{\s}$};
  \node[both] (V\n) at (\c,\yV) {$V_{\s}$};
  \node[both] (z\n) at (\c,\yZ) {$z_{\s}$};
  \node[hwnode] (zh\n) at (\c,\yZhw) {$z^{\mathrm{hw}}_{\s}$};
  \node[hwnode] (Vh\n) at (\c,\yVhw) {$V^{\mathrm{hw}}_{\s}$};
}
\foreach \y in {\yIn,\yI,\yV,\yZ,\yZhw,\yVhw} \node at (\cDots,\y) {$\cdots$};
\ifx\HNchipImage\empty\def\HNchipFill{HNchip}\else\def\HNchipFill{none}\fi
\node[fill=\HNchipFill, rounded corners=1mm, minimum width=16mm, minimum height=12mm,
      inner sep=0, font=\HNfontSmall, text=HNlabel, align=center] (chip) at ({(\bxL+\bxR)/2},\yChip)
      {\ifx\HNchipImage\empty chip photo\else\HNchipImage\fi};

\foreach \a/\b in {0/1, 1/2}{
  \draw[ideal] (I\a) -- (I\b);
  \draw[ideal] (I\a.south east) -- ([yshift=\tipD mm]V\b.west);
  \draw[ideal] (V\a) -- (V\b);
  \draw[ideal] (z\a.north east) -- ([yshift=-\tipD mm]V\b.west);
}
\foreach \n in {0,1,2} \draw[ideal] ([xshift=-2.25mm]V\n.south) -- ([xshift=-2.25mm]z\n.north);
\draw[ideal] (I2) -- (\cDots-3.5,\yI);
\draw[ideal] (V2) -- (\cDots-3.5,\yV);
\draw[ideal] (I2.south east) -- (\cDots-3.5,\yV+2.4);
\draw[ideal] (z2.north east) -- (\cDots-3.5,\yV-2.4);
\foreach \c/\n in {\cA/0, \cB/1, \cC/2}{
  \begin{pgfonlayer}{HNedges}
  \draw[hw] ([xshift=\hwZ mm]zh\n.north) -- ([xshift=\hwZ mm]z\n.south);
  \draw[hw] ([xshift=\hwV mm]Vh\n.north) -- ([xshift=\hwV mm]V\n.south);
  \end{pgfonlayer}
}
\foreach \n in {0,1,2} \draw[plain] (in\n) -- (I\n);
\draw[plain] (\bxL,\yIn) -| (\xInL,\yChip) -- (chip.west);
\draw[plain, draw=HNhw] (chip.north) -- (chip.north |- 0,\yVhw-4.8);
\end{tikzpicture}%
    \caption{\label{fig:MethodsHardwareInTheLoop}%
        Compute graph visualizing the signal flow during \gls{HWITL} training on \gls{BSS2} with hxtorch.
        Hardware substrate and simulation algorithm receive the same input data.
        Before the simulation is started, the forward pass is run on \gls{BSS2}, so that the emulation results, depicted in green, are already present when starting the numerical integration.
        In every time step of the simulation, the observable data is overwritten with the hardware results, after updating the observables according to the numerics of the simulation algorithm, which is represented by the yellow-colored graph elements.
        Hence, the hardware recordings directly influence the simulation results of the subsequent time steps and therefore also the end result of the forward pass.
        In the backward pass, the compute graph constructed by PyTorch mechanisms for the numerics of the simulation while executing the forward pass, is traversed in reverse.
		\vspace{-\baselineskip}
    }
\end{figure}
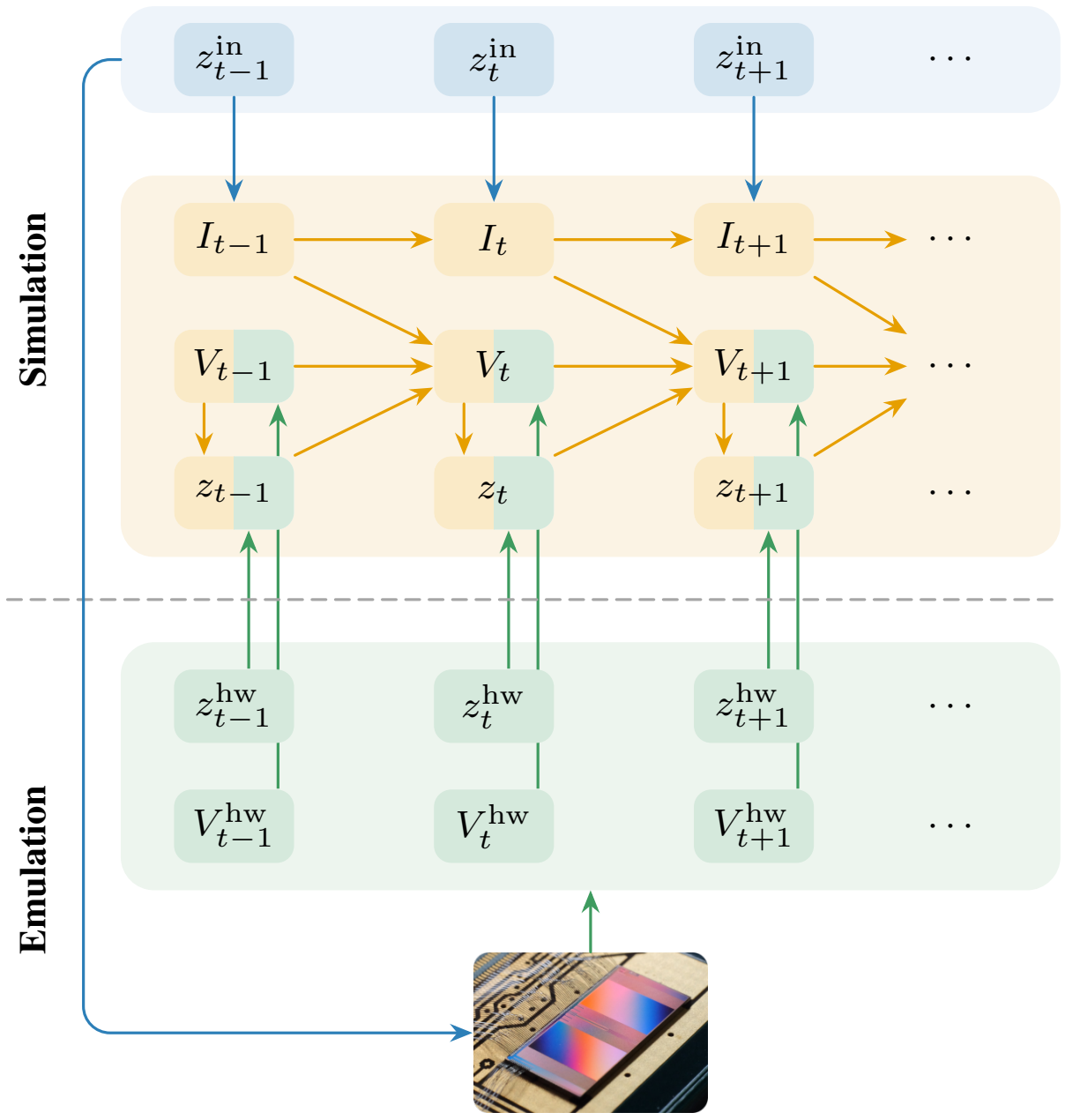

The hxtorch framework~\cite{spilger2023hxtorchsnn,arnold2025scalable} provides a PyTorch-based~\cite{paszke2019pytorch} simulation frontend for the \gls{BSS2} system.
In PyTorch, learning is implemented by constructing a computational graph that represents the mathematical operations of the forward pass as nodes with the data dependencies between them as edges, which is subsequently traversed in reverse direction during the backward pass to calculate gradients.
The same principle applies to the numerical simulation of neuronal dynamics in hxtorch, where the \gls{SNN}'s dynamics are simulated using a time-stepping approach to numerically integrate the differential equations. The backward pass then implements \gls{BPTT} implicitly.
The time domain used in hxtorch corresponds to the on-chip execution wall-clock time, therefore typically used time step intervals are in the order of \SI{1}{\micro\second}.
In contrast, the chip-global neuron column-parallel \gls{ADC} used by default for \gls{HWITL} training has a typical sampling period of roughly \SI{6.25}{\micro\second}.
Interpolation is used to fit the hardware recordings to the simulation time grid.
In hxtorch, \glspl{SNN} are assembled from \emph{simulation modules}, i.e. neuron populations and synaptic projections.
For \gls{HWITL} training, the numerical simulation is still required to construct the computational graph for computing the gradients, but is only executed after the forward pass has been emulated on the \gls{BSS2} hardware.
After the observable data recorded during the hardware execution is transformed from \gls{ADC} units into the value domain of the simulation, it is injected into the forward pass of the numerical simulation by overwriting the simulated observables with the corresponding hardware measurements, while leaving the computational graph and the mathematical operations of the backward pass unaffected~\cite{spilger2023hxtorchsnn}.
Although the parameter updates are numerically calculated based on the mathematical model, they are directly informed by the measurements obtained from the hardware forward pass, see \cref{fig:MethodsHardwareInTheLoop}.

\begin{figure}[tb]
    \centering
    \input{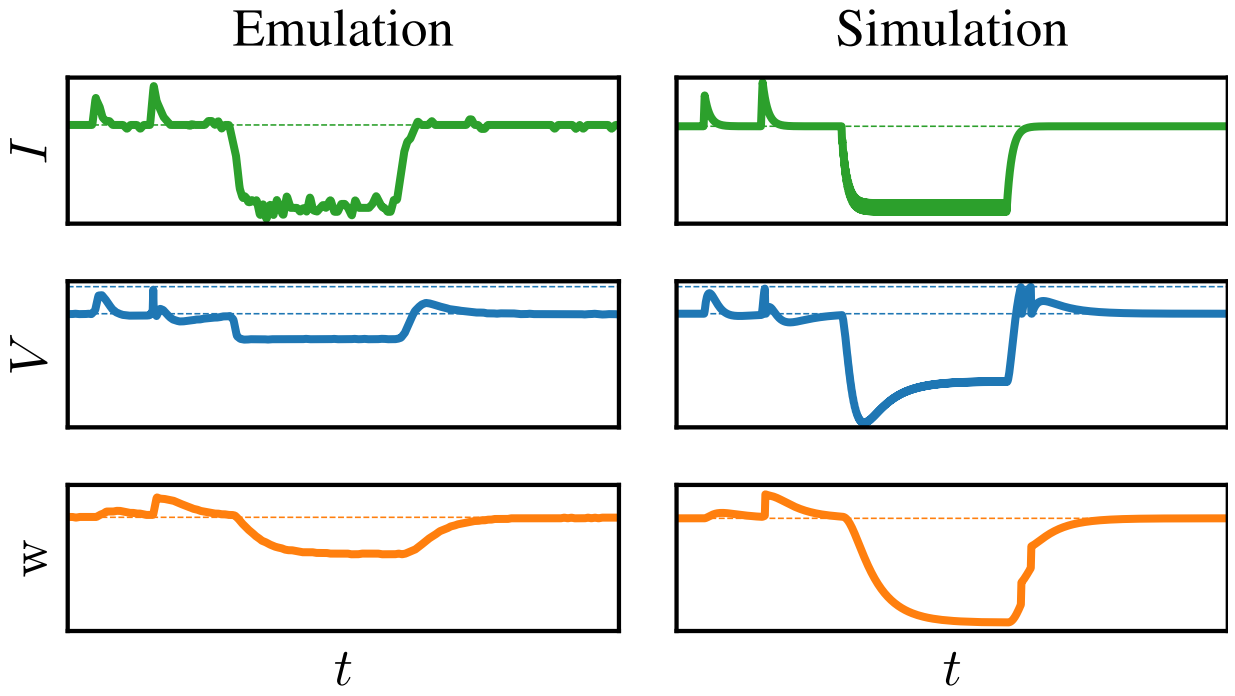}
    \caption{\label{fig:MethodsHwVsSimComparison}%
        Constructed example for a mismatch between the dynamics on \gls{BSS2} and the results of a simulation of the corresponding idealized neuron model in hxtorch.
        Although the behavior of the hardware neuron matches the simulation in the beginning, its dynamics are distorted contradictory to the neuron model, as soon as the membrane voltage saturates at the lower bound.
        As a consequence, the membrane voltage and the adaptation evolve differently than they would according to the idealized neuron model, yielding even a different set of post-synaptic spike events.
		\vspace{-\baselineskip}
    }
\end{figure}

In \cref{fig:MethodsHwVsSimComparison} we show the actual neuronal dynamics emulated on the \gls{BSS2} system, which may differ from the idealized dynamics of the hxtorch simulation due to various hardware-specific effects.

If the influence of these effects can be kept sufficiently small through careful tuning of the hardware operation point or compromises in the network architecture, they do not pose a significant obstacle to \gls{HWITL} training~\cite{cramer2022surrogate,arnold2023spiking}.
In practice, however, achieving this is often challenging as neuron dynamics become more complex, and hardware-specific effects can therefore substantially distort the emulated dynamics.
The resulting mismatch between simulation and hardware can lead to inaccurate parameter updates%
, impairing the training results.

\subsection{Hardware-specific effects of \glsentrylong{BSS2}}

This section briefly introduces the hardware-specific effects observed on \gls{BSS2} that we consider in this work.
Typical to embedded analog circuits, the neuron circuits are subject to fixed-pattern noise, which arises from manufacturing imperfections, causing individual neuron circuits to exhibit different dynamics despite identical configurations.
While per-circuit calibration reduces this mismatch and homogenizes circuit behavior across the substrate, finite parameter resolution, shared parameters and residual circuit-to-circuit variations prevent complete compensation.
In addition, electronic noise leads to temporal fluctuations of voltage levels in the circuits, which we refer to as \emph{dynamic noise}.
Since these fluctuations originate within the neuron circuits, they directly affect the emulated dynamics.
Furthermore, inaccuracies introduced during the digitization of analog signals by the \glspl{ADC} cause additional deviations in the observable recordings, which we term \emph{readout noise}.
The voltage range of the neuron circuits is limited by their supply voltages, resulting in dynamic voltage bounds that constrain the emulated dynamics, whereas the finite input range of the \glspl{ADC} imposes readout bounds that limit the measurable domain of the respective observables.
Similarly, the finite 6-bit resolution and range of the synaptic weights result in weight discretization and potentially weight saturation, respectively, which are not present in the idealized simulation.
Finally, event drops occur when the limited bandwidth of the digital communication infrastructure prevents all generated spike events from being processed in time.

\section{Framework Architecture and\linebreak[4] Substrate Characterization}

In this work, we developed simulation models for each of the aforementioned hardware-specific effects and flexibly integrated them into the hxtorch simulation framework.
The following section presents the models for the hardware-specific effects and their individual integration into the simulation engine.
Additionally, the section also outlines how the user acquires the parameters needed to quantitatively specify the individual hardware-specific effects.
The final part is about the process of dynamic code generation, based on the respective models for the hardware-specific effects, the user chooses to include in the simulation.

\subsection{Models for the individual hardware-specific effects and their implementation}
Depending on the use case, hardware-specific effects are simulated in one of two modes:
\begin{itemize}
\item{Aligning the forward \emph{and} backward pass of the simulation with the hardware behavior during training, resulting in parameter updates that most closely suit actual hardware dynamics.
This mode is called \emph{hardware-aware}, finding application in \gls{HWITL} training, as well as pre-training of \glspl{SNN} in simulation prior to deploying them on the neuromorphic hardware substrate.}
\item{Aligning only the forward pass, but not the backward pass with the hardware dynamics is what we call \emph{hardware-unaware} training, as the gradients are not influenced by the hardware-specific effects, making the parameter update process \enquote{unaware} of them.
This mode is useful for analyzing the influence of the individual hardware-specific effects on the learning dynamics of certain model architectures.
This is interesting for the co-design of future neuromorphic hardware, providing a computationally cheap way of analyzing hardware design tradeoffs on the level of full-scale networks, compared to a detailed circuit simulation, as well as debugging model deployment.}
\end{itemize}

\subsubsection{Fixed-pattern noise}
While kept configurable, in hxtorch, fixed-pattern noise is modeled by introducing neuron-individual deviations from the intended parameter values.
The values are sampled from Gaussian distributions centered around the intended values.
This choice is motivated by previous observations, such as those reported in~\cite[Fig. 2]{pehle2022brainscales2}, which suggest that the effective parameter values implemented in individual circuits follow a Gaussian distribution when configured identically.

To model fixed-pattern noise in a hardware-unaware manner, hxtorch provides a dedicated parameter class defined by a mean and a standard deviation.
Additionally, the objects of this class hold a set of parameter values sampled from the corresponding Gaussian distributions --- one for each neuron in the corresponding population --- which can be manually resampled via a dedicated function call.
These sampled parameter values are utilized for the forward pass, whereas during the backward pass, they are replaced by their intended values, i.e., the means of these normal distributions.
In contrast, this behavior is not desired in hardware-aware mode, where the same parameter values are used in both the forward and backward pass.
This enables black-box modeling to assess, e.g., how robust training is to hardware effects.
The user themselves can either generate the parameter values randomly or, in the case of \gls{HWITL} training, measure the actual hardware values and use them in the simulation.

\subsubsection{Temporal noise}
Similar to fixed-pattern noise, temporal noise is modeled in hxtorch using zero-centered Gaussian distributions.
In the time-discrete simulation, temporal noise is simulated by adding a random increment to the numerical integrator update of each neuronal observable at every time step.
They therefore affect the subsequent neuronal dynamics.
In contrast, readout noise introduced by the \glspl{ADC} does not affect the circuit dynamics but only the recorded measurements.
Accordingly, readout noise is added to the simulation results only after the simulation has been completed.

Since the noise values are sampled independently of other network parameters, such as synaptic weights or neuronal parameters that may be optimized during training, their addition does not affect the backward pass.
Consequently, there is no distinction between hardware-aware and hardware-unaware modes for temporal noise.

For a neuron in its resting state, our model for the temporal noise corresponds to an \gls{OU} process~\cite{bibbona2008ornstein} with observation noise:
\begin{align}
X_t &= \alpha X_{t-1} + \eta_t,
&\quad \eta_t &\sim \mathcal{N}\left(0, \sigma^2_\eta\right),
\label{eq:OUProcessDynamics}\\
\hat{X}_t &= X_t + \epsilon_t = \alpha X_{t-1} + \eta_t + \epsilon_t,
&\quad \epsilon_t &\sim \mathcal{N}\left(0, \sigma^2_\epsilon\right).
\end{align}
Here, $X_t$ represents the observable state and $\hat{X}_t$ its observation at timestep $t$, whereas $\eta_t$ and $\epsilon_t$ represent the dynamic and readout noise increments.
The exponential decay towards the resting potential is resembled through the factor $\alpha < 1$, which the observable is multiplied by in every time step.

When recording the unperturbed observables of resting neurons on hardware, the resulting measurements can be used to extract the standard deviations of dynamic and readout noise:
\begin{align}
\sigma^2_\eta &= \frac{\operatorname{Cov}[\hat{X}_{t+1}, \hat{X}_t]}{\alpha} \left(1-\alpha^2\right) \text{,}
\label{eq:OUDynamicNoise}\\
\sigma^2_\epsilon &= \operatorname{Var}[\hat{X}_t] - \frac{\operatorname{Cov}[\hat{X}_{t+1}, \hat{X}_t]}{\alpha} \text{.}
\end{align}

hxtorch provides a fully automated helper function that performs these measurements on the membrane and adaptation circuits of all neurons on a chip.
It then extracts the standard deviations of both noise components, as described above, and scales them appropriately for a true-to-scale noise reproduction in the value domain of the simulation.
The returned objects contain the neuron-individual noise parameters and can be passed directly to the neuron modules as constructor arguments, after being adapted to the size of the respective neuron populations.

\begin{figure}[tb]
\centering
\input{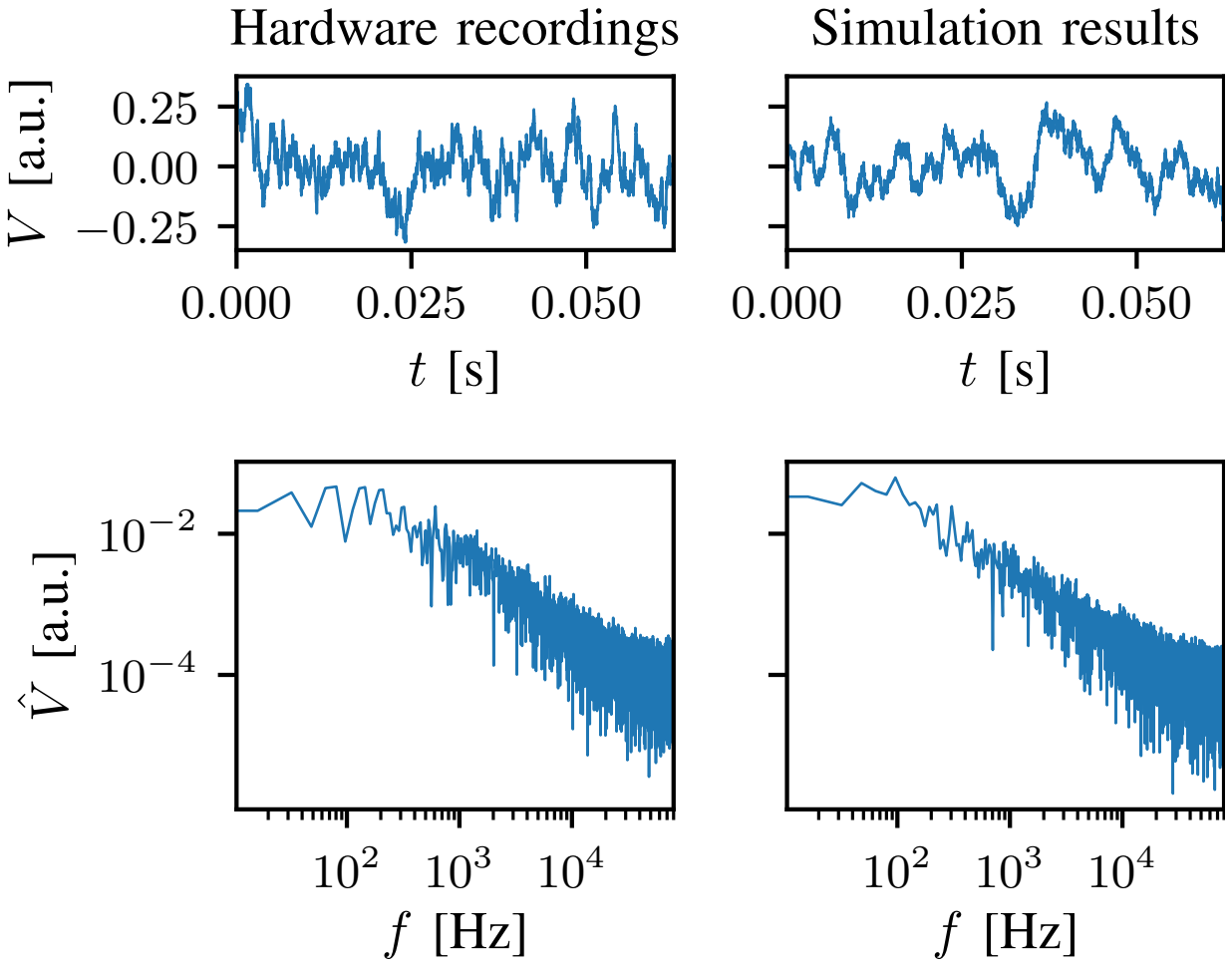}
\caption{\label{fig:ResultsNoiseTracesAndSpectra}%
Comparison between temporal noise observed on hardware and a corresponding recreation in simulation, using our model for temporal noise (see \cref{eq:OUProcessDynamics}).
The left side shows the membrane voltage trace recorded from a neuron circuit on \gls{BSS2} together with its spectrum obtained via a Fourier transform of the trace.
From this hardware recording, the corresponding magnitudes of dynamic and readout noise were extracted by the bespoke helper function and subsequently used to recreate the noise in simulation, shown on the right.
The qualitative similarity between hardware recordings and the simulation results shows that our model is suited for characterizing and mimicking the temporal noise on the neuron circuits of \gls{BSS2}.
\vspace{-\baselineskip}
}
\end{figure}

\Cref{fig:ResultsNoiseTracesAndSpectra} visualizes the recreation of a noise trace in simulation using measurements obtained from hardware by the implemented helper function.
The simulation uses the noise parameters extracted from these very measurements.

\subsubsection{Voltage range bounds}
In a similar manner as for the temporal noise, dynamic bounds are applied to the updated observables at every simulation time step, whereas readout bounds are applied only after the simulation has been completed.
The order in which the range bounds are applied, relative to temporal noise, differs between the dynamic- and readout effects.
Dynamic range bounds are applied before dynamic noise, since voltage changes caused by electronic noise are not hard-limited by the supply voltage.
In contrast, readout bounds are applied after readout noise, as the digital output range of the \glspl{ADC} has fixed limits.

During the forward pass, the bounds are implemented using the saturation function \texttt{torch.saturate()} with hard upper and lower limits.
For the backward pass, this function is replaced by a surrogate, in order to prevent vanishing gradients that might cause the training to get stuck in states, where observables are saturated.
The default surrogate is an exponential roll-off function, which has a linear section centered between two exponential roll-offs towards the bounds.

The user can also provide a custom surrogate function.
When range limits are modeled in hardware-unaware mode, the gradient is simply passed to the preceding node in the computational graph without applying the derivative of the surrogate function to it.

For convenience, hxtorch provides a dedicated class named \texttt{Bounds} for handling range bounds.
In addition to the values of the range limits, this class stores the surrogate function and a flag that determines whether the bounds should be applied in hardware-aware or hardware-unaware mode.%

\begin{figure}[tb]
\centering
\input{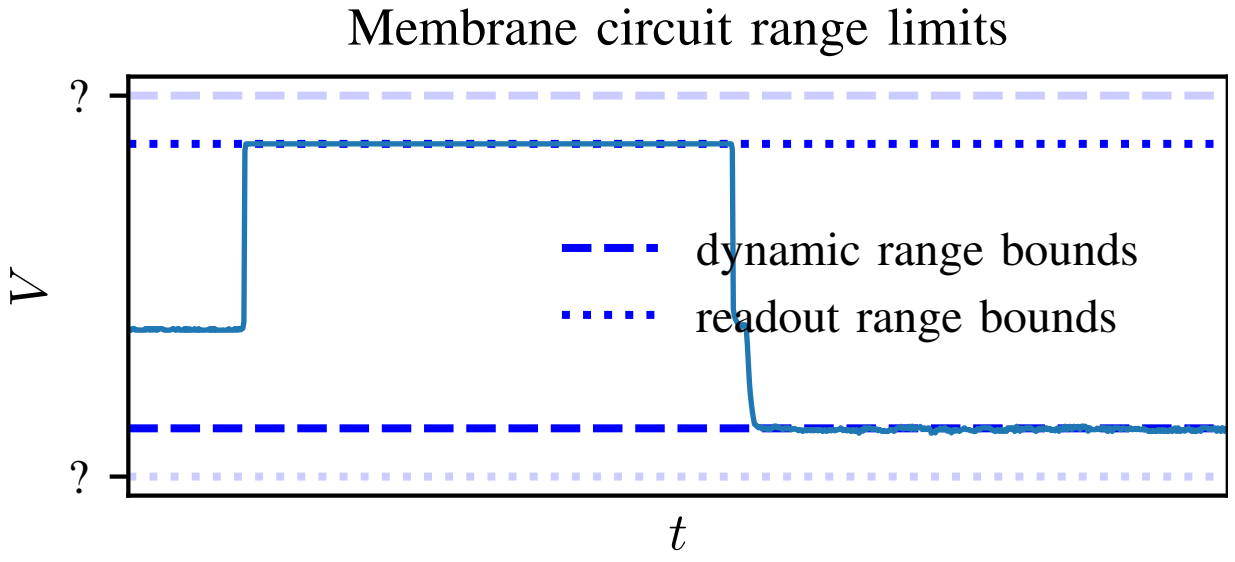}
\caption{\label{fig:ResultsMembraneVoltageBounds}%
Recordings from a neuron circuit on \gls{BSS2} showing the membrane voltage being driven into saturation at both ends.
This recording, as well as the opaquely displayed bound levels and types inferred from it, stem from the mentioned helper function.
While hitting the upper bound, the membrane voltage trace is flat, therefore being identified as readout range limit, whereas the lower bound is estimated to be a dynamic range bound, as the membrane voltage is still jittering slightly while being held at its lower limit.
As the transparently displayed bound levels show, only one type of upper and lower bounds each can actually be reached in the recordings, and therefore quantitatively determined.
	\vspace{-\baselineskip}
}
\end{figure}

As with temporal noise, hxtorch provides a function for measuring the range bounds of the membrane and adaptation voltage on \gls{BSS2}.
For each circuit, the voltage is driven into saturation at both bounds while recording it.
The voltage is held at each limit for a certain period of time to distinguish between dynamic and readout range limits.
For this distinction, we exploit the fact that dynamic range saturation still exhibits noise-induced jitter.
In contrast, the \glspl{ADC} consistently return the minimum or maximum digital value when a readout range bound is exceeded.
Both cases are illustrated in \cref{fig:ResultsMembraneVoltageBounds}.

Similar to the noise measurements, the transformation of the measurement results into the value domain of the simulation is performed automatically.
The function returns corresponding \texttt{Bounds} objects, which can be passed directly to the neuron modules in the same way as the noise objects.

\subsubsection{Weight discretization and weight saturation}
The simulation of weight discretization and weight saturation in hxtorch is configured via constructor arguments of the synapse module.
The weight limits are specified using a \texttt{Bounds} object, while the discretization step size is defined by a floating-point value.
Both the discretization step size and the weight bounds need to be specified in units of \gls{DAC} increments corresponding to the on-chip synaptic weights.
Accordingly, the default value for the discretization step size is $1$ and the weight bounds are $\pm 63$, which matches the \gls{BSS2} synapse circuits.
In hxtorch, a scaling factor transforms the weight values from units of \gls{DAC} increments into the value domain of the simulation.
This scale is implicitly applied to the weight bounds and the discretization step width to scale them appropriately for the simulation.
The weight bounds are modeled in the same way as the voltage range bounds.
Weight discretization, in contrast, is implemented using a simple rounding function, which naturally does not affect the gradients during the backward pass.%

\subsubsection{Loss of Spike Events}
On \gls{BSS2}, the digitally processed spike events are subject to loss at data interfaces. %
This can occur when forwarding spike events to the synaptic drivers due to bandwidth limitations, or when reading out events to the \gls{FPGA}.
The former affects the emulated network dynamics, whereas event loss during readout is only observed in the returned data.

To model both cases in hxtorch, the user can pass a custom event processing function to the synapse and neuron modules during construction.
Such an event processing function must accept a one-hot encoded tensor containing the spike data, modify it, and return a one-hot encoded tensor of the same shape.
The event processing function of the synapse module is applied during the simulation to incoming events at a synapse layer.
This only influences the synaptic input currents of the subsequent neuron layer, but not the event data returned to the user.
In contrast, the event-drop function of the neuron module is applied to the output spikes of a neuron population after the simulation has completed, immediately before they are returned to the user.
Hence, the simulation dynamics are not influenced by this operation.

\Cref{fig:ResultsMockModeOverview} gives an overview, where the models for the different hardware-specific effects come into play in the course of a simulation run.

{
\begin{figure*}[tbp]
    \centering
    \input{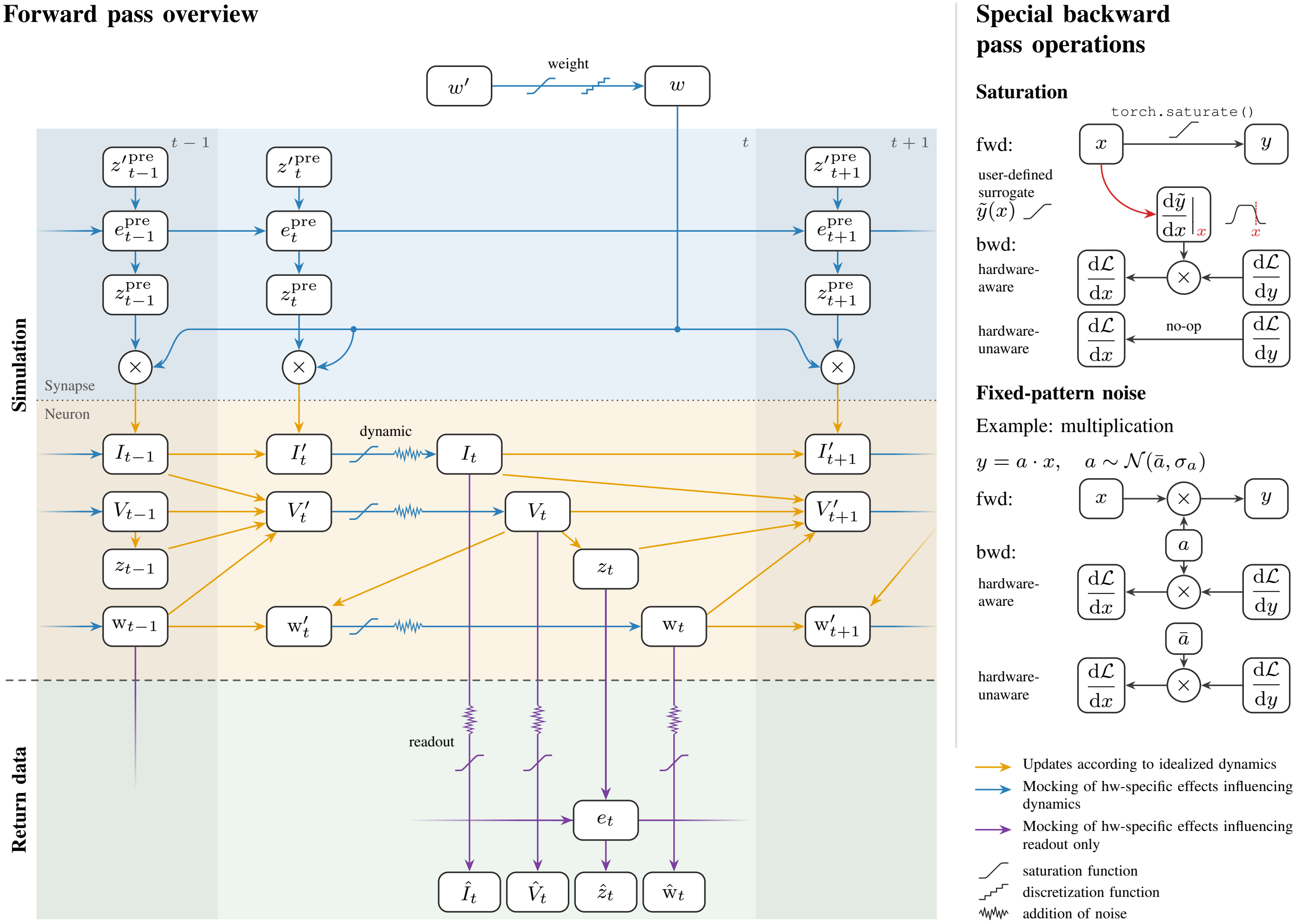}
    \caption{%
       \label{fig:ResultsMockModeOverview}%
       Data flow in the hxtorch simulation with mocking of all hardware-specific effects enabled.
       On the left, the data flow of the forward pass for the \gls{AdEx} model is illustrated (no hardware recordings are injected during the forward pass as shown in \cref{fig:MethodsHardwareInTheLoop}).
       The \enquote{Simulation} section includes all operations influencing synaptic and neuron model dynamics, i.e. have an impact on the calculations in the following time steps.
       Yellow graph edges represent operations/data flow modeling the idealized dynamics.
       Blue edges indicate operations introduced to model hardware-specific effects.
       Primed variables represent algorithmic results of the idealized model, their non-primed counterparts represent results including hardware-specific effects.
       The synaptic event processing function $e^\text{pre}$ accounts for loss of input events, thereby influencing the model dynamics. %
       Dynamic range bounds and temporal noise are applied to the synaptic input current $I$, the membrane voltage $V$, and the adaptation current $\text{w}$.
       The \enquote{Return data} section contains operations performed after the numerical integration.
       Purple edges represent operations that are conducted after the numerical integration process, and thus only have a time-step-constrained influence on the finally returned observable data (hatted symbols).
       The right side shows the data flow during the backward pass for both hardware-specific effects with non-trivial backward functions:
       saturation, where the user-defined surrogate defaulting to the exponential roll-off function is used for gradient calculation in the hardware-aware mode and the gradients are not influenced during hardware-unaware backpropagation, and fixed-pattern noise-induced circuit-to-circuit parameter mismatch, where we look at the example of a multiplication with a \enquote{noisy} parameter value.
       Depending on the selected backward mode, either the sampled value $a$ or the corresponding mean $\bar{a}$ is used for the gradient computation.
	   \vspace{-1.5\baselineskip}
    }
\end{figure*}
}

\subsection{Composable simulation using code generation}

Depending on the use case --- such as isolating a single non-ideality for co-design studies or combining multiple calibrated effects for hardware-aware training --- users typically require only a specific subset of the hardware-specific effects.%

Furthermore, these subsets can differ across individual network modules, such as synapse projections and neuron populations.
Supporting arbitrary combinations cleanly requires an implementation that remains modular and maintainable as new hardware models are added.

In eager PyTorch execution, inserting optional non-ideality operations between intermediate state updates within a single time step involves a trade-off between readability, structural fragmentation, and maintainability.
Scattering conditional checks throughout the integration step clutters the numerical update equations with configuration logic, whereas decomposing every intermediate state transition into fine-grained Python callbacks fragments the step execution across numerous small hooks.
Conversely, maintaining standalone implementations for every valid combination leads to exponential code duplication as new effects and observables are added.

\begin{figure}[htb]
    \centering
    \definecolor{CGfunnelTop}{HTML}{F6F9FC}%
\definecolor{CGfunnelBottom}{HTML}{CFE0EF}%
\definecolor{CGfeatA}{HTML}{2C7FB8}%
\definecolor{CGfeatB}{HTML}{7B3FA0}%
\definecolor{CGcomment}{HTML}{6A6A6A}%
\definecolor{CGon}{HTML}{2E9D49}%
\definecolor{CGoff}{HTML}{D62728}%
\definecolor{CGneutral}{HTML}{3A3A3A}%
\definecolor{CGunused}{HTML}{9A9A9A}%
\def\CGfontMain{\fontsize{8}{9.6}\selectfont}%
\def\CGfontSmall{\fontsize{6}{7}\selectfont}%
\def\CGtint{20}%
\def\CGcode{\fontsize{8}{9.6}\selectfont\ttfamily}%
\begin{tikzfadingfrompicture}[name=CGfadeX, x=1mm, y=1mm]%
  \path (-100,-100) rectangle (100,100);%
  \fill[transparent!0] (-100,-100) rectangle (0,100);%
  \shade[left color=transparent!0, right color=transparent!100] (0,-100) rectangle (1,100);%
\end{tikzfadingfrompicture}%
\begin{tikzfadingfrompicture}[name=CGfadeY, x=1mm, y=1mm]%
  \path (-100,-100) rectangle (100,100);%
  \fill[transparent!0] (-100,0) rectangle (100,100);%
  \shade[top color=transparent!0, bottom color=transparent!100] (-100,-1) rectangle (100,0);%
\end{tikzfadingfrompicture}%
\ifdefined\CGdimA\else\newdimen\CGdimA\newdimen\CGdimB\fi
\settowidth\CGdimA{\CGcode\char123 clamp\char95 voltage\char125}%
\settowidth\CGdimB{\CGcode\char123 add\char95 random\char95 noise\char95 voltage\char125}%
\begin{tikzpicture}[x=1mm, y=1mm, font=\CGfontMain, line cap=round, line join=round]
\tikzset{
  CGlw/.style={line width=0.6pt},
  CGtip/.style={-{Stealth[length=1.7mm,width=1.35mm]}},
  code/.style={anchor=base west, inner sep=0, font=\CGcode, text=CGneutral},
  slot/.style={fill=#1!\CGtint, rounded corners=1mm, inner sep=0.9mm,
               minimum width=\slotW mm, minimum height=5.6mm},  %
  option/.style={fill=#1!\CGtint, rounded corners=1mm, inner sep=0,
               minimum height=5.6mm},
}
\def\W{86.46}                     %
\def\cx{2.4}                      %
\def\lh{3.5}                      %
\pgfmathsetmacro\slotW{max(\CGdimA,\CGdimB)/2.845276+1.9}%
\pgfmathsetmacro\slotR{\cx-0.9+\slotW}%
\def\fL{0.2}
\pgfmathsetmacro\fR{\slotR+(\cx-0.9-\fL)}%
\pgfmathsetmacro\fC{(\fL+\fR)/2}  %
\pgfmathsetmacro\hF{(\fR-\fL)/2}  %
\def\fNeck{2.6}                   %
\def\yWall{-35}                   %
\def\yNeck{-48.5}                 %
\def\yExec{-53}                   %
\def\ySA{-16} \def\ySB{-22.9}     %
\pgfmathsetmacro\xRB{\slotR+3.6}%
\def\xOB{81} \def\wOB{5.4}        %
\pgfmathsetmacro\xOA{\xRB+2.4}%
\pgfmathsetmacro\wOA{\xOB-1.3-\xOA}%
\def\fadeX{8}                     %
\def\yTop{-3.5}                   %
\path[use as bounding box] (0,\yTop) rectangle (\W,\yExec-3);

\def\CGh#1{((#1) >= \yWall ? \hF : ((#1) <= \yNeck ? \fNeck :
   \fNeck + (\hF-\fNeck)*(1 - (3*((\yWall-(#1))/(\yWall-\yNeck))^2
                               - 2*((\yWall-(#1))/(\yWall-\yNeck))^3))))}
\newcommand\CGline[3][]{\node[code, #1] at (\cx,#2) {#3};}

\node[anchor=east, inner sep=0, font=\CGcode] (exL) at (\fC-\fNeck-0.7,\yExec) {exec(};
\node[anchor=west, inner sep=0, font=\CGcode] at (\fC+\fNeck+0.7,\yExec) {)};
\path (exL.south) coordinate (spoutEnd);
\def\CGfunnel{(\fL,\yTop) -- (\fL,\yWall)
  -- plot[variable=\y, domain=\yWall:\yNeck, samples=60] ({\fC-\CGh{\y}},\y)
  -- (\fC-\fNeck,0 |- spoutEnd) -- (\fC+\fNeck,0 |- spoutEnd)
  -- plot[variable=\y, domain=\yNeck:\yWall, samples=60] ({\fC+\CGh{\y}},\y)
  -- (\fR,\yTop) -- cycle}
\shade[top color=CGfunnelTop, bottom color=CGfunnelBottom] \CGfunnel;

\begin{scope}
\clip \CGfunnel;
\pgfsetfading{CGfadeY}{\pgftransformshift{\pgfpoint{0pt}{-30mm}}\pgftransformyscale{6}}%
\begin{scope}[transparency group]
\pgfsetfading{CGfadeX}{\pgftransformshift{\pgfpoint{\fR mm-1.5mm-\fadeX mm}{0pt}}\pgftransformxscale{\fadeX}}%
\begin{scope}[transparency group]
  \CGline[text=CGcomment]{-8.2}{\# Voltage}
  \CGline{-11.7}{v = v + dt / c * (i + g\char95 l * (leak - v)\char123 exponential\char95 term\char125\char123 adaptation\char95 v\char95 dgl\char125)}
  \CGline[text=CGcomment]{-29.6}{\# Current}
  \CGline{-29.6-\lh}{i = i * (1 - dt / tau\char95 syn) + input[ts]}
\end{scope}
\end{scope}
\end{scope}
\node[slot=CGfeatA, font=\CGcode, text=CGfeatA, anchor=west, align=left, text width=\slotW mm-1.8mm]
  (slotA) at (\cx-0.9,\ySA) {\char123 clamp\char95 voltage\char125};
\node[slot=CGfeatB, font=\CGcode, text=CGfeatB, anchor=west, align=left, text width=\slotW mm-1.8mm]
  (slotB) at (\cx-0.9,\ySB) {\char123 add\char95 random\char95 noise\char95 voltage\char125};

\newcommand\CGoption[5]{%
  \node[option=#1, anchor=west, minimum width=\wOA mm] (#3) at (\xOA,#4) {};
  \begin{scope}
    \clip[rounded corners=1mm] (#3.south west) rectangle (#3.north east);
    \pgfsetfading{CGfadeX}{\pgftransformshift{\pgfpoint{\xOA mm+\wOA mm-1.2mm-\fadeX mm}{0pt}}\pgftransformxscale{\fadeX}}%
    \begin{scope}[transparency group]
      \node[code, text=#2, anchor=west] at (\xOA+0.9,#4) {\vphantom{(}#5};
    \end{scope}
  \end{scope}}
\CGoption{CGfeatA}{CGneutral}{oA1}{\ySA}{"v = saturate(v, dynamic\char95 range\char95 voltage)"}
\node[option=CGunused, minimum width=\wOB mm, font=\CGcode, text=CGunused, anchor=west] (oA2) at (\xOB,\ySA) {""};
\CGoption{CGunused}{CGunused}{oB1}{\ySB}{"v = RandomNoiseAdd.apply(v, random\char95 noise\char95 voltage.sample(v.shape))"}
\node[option=CGfeatB, minimum width=\wOB mm, font=\CGcode, text=CGneutral, anchor=west] (oB2) at (\xOB,\ySB) {""};
\node[inner sep=0, font=\CGfontMain] at (oA1.center |- 0,\ySB-8.6) {$\vdots$};
\node[inner sep=0, font=\CGfontMain] at (oA2.center |- 0,\ySB-8.6) {$\vdots$};
\def\yMark{-9.6}
\node[font=\CGfontMain\bfseries, inner sep=0] at ({(\xOA+\xOB+\wOB)/2},-5.4) {User's choice};
\path (oA1.center) coordinate (mA) (oA2.center) coordinate (mB);
\draw[CGon, line width=1pt] ([shift={(-1.1,0.1)}]mA |- 0,\yMark) -- ([shift={(-0.3,-0.9)}]mA |- 0,\yMark) -- ([shift={(1.2,1.3)}]mA |- 0,\yMark);
\draw[CGoff, line width=1pt] ([shift={(-1,-1)}]mB |- 0,\yMark) -- ([shift={(1,1)}]mB |- 0,\yMark)
                             ([shift={(-1,1)}]mB |- 0,\yMark) -- ([shift={(1,-1)}]mB |- 0,\yMark);

\draw[CGlw, CGtip, draw=CGfeatA, shorten <=0.4mm] (oA1.west) -- (slotA.east);
\draw[CGlw, CGtip, draw=CGfeatB, rounded corners=1.5mm] ([yshift=-0.4mm]oB2.south) |- (\xRB,\ySB-5.2) |- (slotB.east);
\end{tikzpicture}%
    \caption{\label{fig:ResultsCodeAssemblySchematic}%
        Schematic visualizing the code assembly process for the simulation algorithm.
        Depending on the user's choice of which hardware-specific effects to consider in the simulation, either the according code snippet or an empty string is inserted into the corresponding format field.
        Once assembled, the code for the simulation algorithm is executed via Python's \texttt{exec()} function.
	   \vspace{-1.5\baselineskip}
    }
\end{figure}
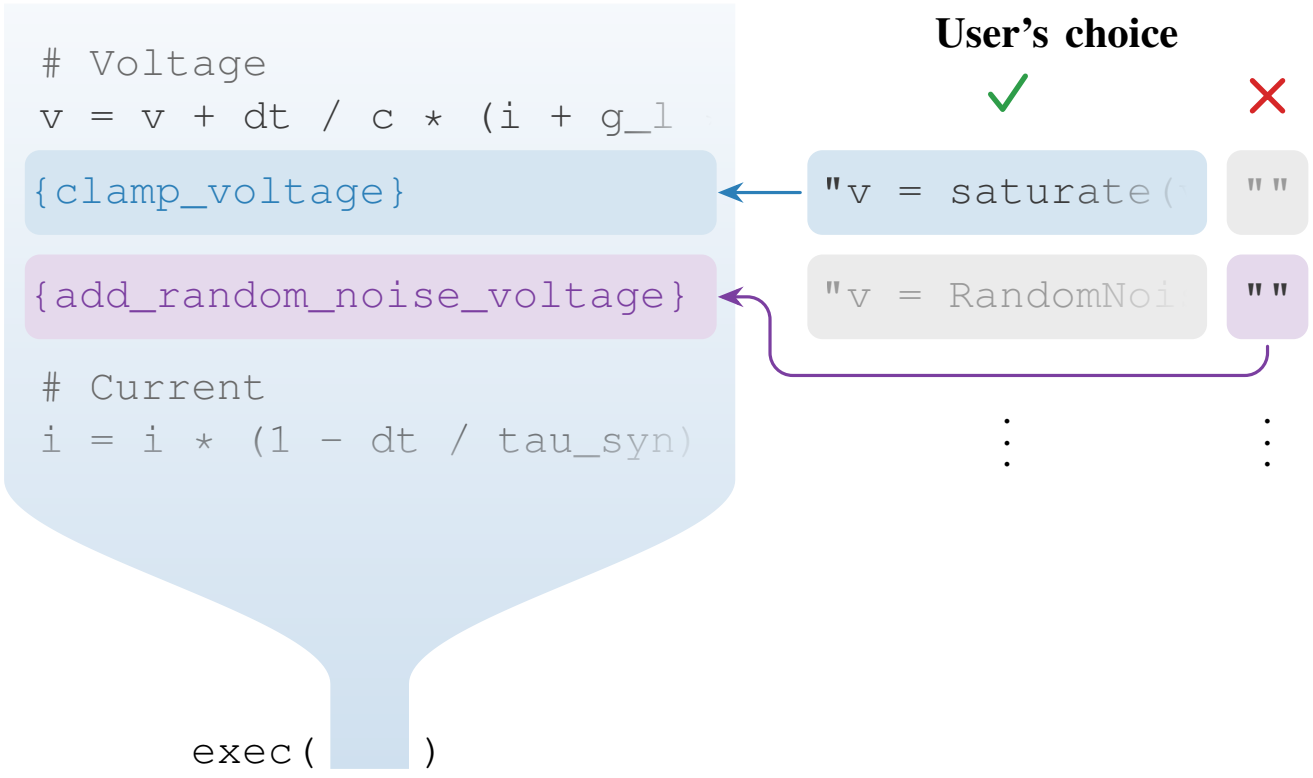

To preserve modularity while avoiding combinatorial code duplication, hxtorch assembles the simulation code at runtime from decoupled building blocks (see \cref{fig:ResultsCodeAssemblySchematic}).
Through the hxtorch \acrlong{UI}, each hardware-specific effect can be enabled or disabled individually per module --- for instance, configuring dynamic and readout noise or range bounds independently for the synaptic input current, membrane voltage, and adaptation current.
Each configuration option maps to a Boolean flag that determines whether the corresponding self-contained code snippet is included in the simulation algorithm.

Immediately before simulation execution, hxtorch populates a base code template, which contains the mandatory numerical integration steps alongside named format placeholders, by substituting each placeholder with either its corresponding effect snippet or an empty string, according to the active flags.

The resulting module-specific code is then executed via Python's built-in \texttt{exec()} function during time-stepping.

\section{Discussion}
In this work, we model the hardware-specific non-idealities of mixed-signal neuromorphic substrates at the behavioral level.
To this end, we focused on the underlying hardware-specific effects of the \gls{BSS2} neuromorphic system and developed behavioral models for the time-discrete simulation engine of %
hxtorch, our PyTorch-based training framework.
We integrated these models into the simulation backend as modular components and extended hxtorch's \acrlong{API} to expose this flexible parameterization to the user.

Specifically, we extended hxtorch with support for modeling circuit-to-circuit mismatch in neuron parameters, circuit-intrinsic noise and dynamic range bounds, readout-induced noise and readout range bounds, weight discretization and saturation, and lossy spike communication.
Furthermore, we developed an automated characterization routine that performs hardware measurements on the \gls{BSS2} system and infers all parameters required to quantitatively reproduce both types of range limitations and noise in simulation.

Depending on the intended application, users can choose whether hardware-specific effects should be accounted for exclusively in the forward pass or also in the backward pass.
The former enables the investigation of how individual hardware-specific effects can influence the learning behavior of \glspl{SNN} in the controlled environment of a simulation, which is an essential aspect of software/hardware co-design.
In contrast, hardware-aware training of neural networks requires adapting not only the forward pass but also the backward pass, and thus the resulting parameter updates, to the non-idealities present on the respective hardware substrate.

To provide users with fine-grained control over which effects are modeled in which parts of the network and how they are incorporated, we developed a just-in-time code generation process.
Immediately before execution, the simulation algorithm is assembled from a set of predefined code components according to the user's configuration.
This ensures that only the code components required for the selected hardware-specific effects are included in the resulting simulation algorithm.

While eager PyTorch execution motivates string-based template assembly in hxtorch, the underlying compositional design is not tied to code generation.
In compiled graph modes --- such as PyTorch's \texttt{torch.compile} (or TorchScript) and JAX-based \cite{jax2018github} \gls{SNN} libraries like jaxsnn~\cite{mueller2024jaxsnn} --- the same decoupled effect primitives and per-module Boolean flags can instead be realized through functional composition, where static conditionals resolved at trace or compile time include only the active numerical operations without runtime string manipulation.

This work enables users to conveniently reproduce the hardware dynamics of \gls{BSS2} with a high degree of automation.
By employing the hardware-aware mode, training in hxtorch promises to be made robust against the hardware-specific effects of neuromorphic substates, like \gls{BSS2}.
Furthermore, our framework enables building and training resilient models that generalize across a wide range of substrate instances.
Although encountering hardware-specific non-idealities \chreplaced{could previously}{can also} be largely avoided through manual control measurements and iterative adjustments of the hardware parameterization, this manual effort is often an inefficient use of time, even for experts.
Automatically accounting for these effects in the backward pass promises effective learning even in their presence, saving time for system experts while allowing users without specialized hardware expertise to make productive use of the substrate for training \glspl{SNN}, without having to account for hardware constraints themselves.

Existing simulators for the DYNAP substrate family~\cite{moradi2018dynaps, richter2024dynapse2} --- specifically DynapSim~\cite{cakal2024gradient} and the PyTorch-based ARCANA~\cite{quintana2025realistic} framework --- handle synaptic weight discretization and circuit-to-circuit parameter mismatch in a similar manner during off-chip training.
However, their scope is limited to these two static effects.
Neither framework models time-varying or boundary non-idealities inherent to mixed-signal circuits --- such as temporal dynamic noise, readout noise, dynamic and readout range saturation, or lossy spike communication --- nor do they provide automated hardware characterization or a hardware-unaware mode for software-hardware co-design.

In contrast, our extensions to hxtorch capture the fundamental non-idealities inherent to mixed-signal neuromorphic hardware.
Although we parameterized and validated the framework on \gls{BSS2}, the modeled effects apply across mixed-signal substrates, and the modular, runtime-assembled implementation makes it straightforward to adapt or extend to other neuromorphic architectures.

Our previous simulator for the \acrlong{BSS1} wafer-scale system~\cite{schmidt2023commissioning,schemmel2010iscas}, the \gls{ESS}~\cite{petrovici2014characterization} likewise covers only a subset of the non-idealities supported here.
Unlike our modular approach, the \gls{ESS} incorporates a partially clock-accurate model of the \acrlong{BSS1} digital interconnect.
While this tightly coupled transport simulation automatically reproduces event jitter and event loss, it cannot be readily adapted to different event-communication schemes.
By contrast, hxtorch abstracts interface effects into custom event-processing functions, trading out-of-the-box interconnect modeling for runtime efficiency and substrate portability.

A similar distinction applies to SIMBRAIN~\cite{xu2026simbrain}, a hardware-accurate simulator for memristor-based synaptic arrays.
While SIMBRAIN models memristor-specific device physics that do not arise in CMOS-based substrates like \gls{BSS2}, both frameworks share abstractions for synaptic weight discretization and device- or circuit-to-circuit mismatch.
Beyond memristor-specific device effects absent in CMOS substrates\chdeleted{ such as \gls{BSS2}}, SIMBRAIN focuses on evaluation on a behavioral level and software-hardware co-design, whereas hxtorch combines co-design with gradient-based hardware-aware training of \glspl{SNN}.

Compensating for analog circuit non-idealities through hardware-aware training is specific to analog and mixed-signal substrates and does not arise on deterministic digital architectures.
Accordingly, behavioral frameworks for digital neuromorphic platforms, such as Compass~\cite{preissl2012compass} for IBM's TrueNorth~\cite{merolla2014million} and the NorthPole Validator~\cite{andreopoulos2025northpole} for NorthPole~\cite{dharmendra2023neural}, focus exclusively on software-hardware co-design and deployment validation.

Overall, behavioral modeling is well established for software-hardware co-design across novel neuromorphic architectures.
Beyond existing substrates, this approach also enables evaluating larger-scale systems that have not yet been scaled in hardware;
although typically slow, it could be useful for investigating specific architectural aspects.
For mixed-signal substrates, however, pairing behavioral simulation with substrate-aware gradient computation is equally critical --- enabling researchers to train models effectively without specialized analog circuit expertise and supporting the broader adoption of mixed-signal neuromorphic hardware.

Several directions remain for future work.
While this study focuses on formalizing the behavioral models and automated hardware characterization, quantifying the resulting convergence and accuracy benefits of substrate-aware gradients on end-to-end training benchmarks is currently underway.
Beyond point-neuron dynamics, the modeling abstractions can be extended to richer circuit primitives supported by \gls{BSS2}, including multi-compartmental neuron models with active dendrites.
Similarly, extending the framework to synaptic plasticity, homeostatic behavior or other online mechanisms --- in which on-chip controllers read out local analog observables to update circuit parameters --- will capture device mismatch, noise, and saturation within self-contained adaptive processes.

On the simulation side, scaling to larger network topologies will require further runtime optimization.
Because our architecture configures non-idealities per module, it naturally supports mixed-fidelity behavioral simulations that apply detailed circuit models only to critical sub-populations while simulating the remainder of the network with faster, simplified dynamics.
For even higher architectural fidelity in software-hardware co-design, the behavioral analog models could also be coupled with cycle-accurate simulations of the digital control and event-routing fabric.
Finally, porting these substrate-aware abstractions from time-gridded simulation in hxtorch to our event-driven training framework \texttt{jaxsnn}~\cite{mueller2024jaxsnn} will eliminate fixed time-step discretization and leverage JAX's function transformation capabilities to accelerate behavioral simulation, though this requires reformulating the underlying non-ideality models to fit an event-based paradigm.

\section*{Acknowledgements}
\addcontentsline{toc}{section}{Acknowledgment}

This work has received funding from
the EC Horizon Europe Framework Programme
under grant agreement
101147319 (EBRAINS 2.0)
and the \foreignlanguage{ngerman}{Deutsche Forschungsgemeinschaft} (DFG, German Research Foundation) under Germany's Excellence Strategy EX 2181/1-390900948 (the Heidelberg STRUCTURES Excellence Cluster)%
.

\section*{Author Contributions}\label{sec:author_contributions}

We give contributions in the \textit{CRediT} (Contributor Roles Taxonomy) format:
\textbf{TA}: Conceptualization, methodology, software, investigation, resources, writing — original draft, writing — reviewing \& editing, visualization;
\textbf{EA}: Conceptualization, methodology, software, resources, writing — original draft, writing — reviewing \& editing, supervision;
\textbf{EM}: Conceptualization, methodology, resources, writing — original draft, writing — reviewing \& editing, supervision, project administration, funding acquisition;
\textbf{JS}: Writing — reviewing \& editing, supervision, funding acquisition.

\printbibliography

\end{document}